\documentclass[conference]{IEEEtran}
\IEEEoverridecommandlockouts
\usepackage{cite}
\usepackage{amsmath,amssymb,amsfonts}
\usepackage{graphicx}
\usepackage{booktabs,array}
\usepackage[hidelinks]{hyperref}
\usepackage{jabbrv}
\usepackage[table]{xcolor}
\definecolor{tabgray}{gray}{0.94}
\hypersetup{pdftitle={Barycentric Prototype Learning for Multilingual EEG Speech Decoding},pdfauthor={Jung-Sun Lee; Ha-Na Jo; Eunyeong Ko},pdfkeywords={brain-computer interfaces, electroencephalogram, speech decoding, multilingual transfer, prototype learning}}
\newcommand{\normed}[1]{\nu\!\left(#1\right)}
\newcommand{\sources}{\mathcal{S}}
\newcommand{\relset}{\mathcal{R}}
\DeclareMathOperator{\diag}{diag}

\title{Barycentric Prototype Learning\\for Multilingual EEG Speech Decoding%
\thanks{This work was partly supported by the Institute of Information \& Communications Technology Planning \& Evaluation (IITP) grant funded by the Korea government (MSIT) (No. RS-2019-II190079, Artificial Intelligence Graduate School Program (Korea University)) and the National Research Foundation of Korea (NRF) grant funded by the Korea government (MSIT) (No. RS-2026-25608054, Development of Agentic Brain-To-Speech Technology Based on a Neural Foundation Model).}}

\author{
\IEEEauthorblockN{Jung-Sun Lee}
\IEEEauthorblockA{
\textit{Dept. of Artificial Intelligence}\\
\textit{Korea University}\\
Seoul, Republic of Korea\\
jungsun\_lee@korea.ac.kr
}
\and
\IEEEauthorblockN{Ha-Na Jo}
\IEEEauthorblockA{
\textit{Dept. of Artificial Intelligence}\\
\textit{Korea University}\\
Seoul, Republic of Korea\\
hn\_jo@korea.ac.kr
}
\and
\IEEEauthorblockN{Eunyeong Ko}
\IEEEauthorblockA{
\textit{Dept. of Artificial Intelligence}\\
\textit{Korea University}\\
Seoul, Republic of Korea\\
eunyeong\_ko@korea.ac.kr}}

\begin{document}
\maketitle

\begin{abstract}
Multilingual speech decoding from electroencephalogram signals requires a classifier that can accommodate different label inventories, not only a reusable neural encoder. We propose UniSpeechEEG, a barycentric speech intent prototype framework built on a pretrained electroencephalogram (EEG) foundation encoder. Its idea is to generate dataset-specific classifier prototypes from a shared speech-label graph rather than learn an independent output head for each dataset. Metadata-defined correspondences map phonological, articulatory, semantic, and translation relations to canonical speech nodes. Relational message passing produces shared node representations, and each candidate label reads out a normalized barycentric combination as its classifier prototype. In our experiments, the EEG backbone is frozen, and the shared projection and prototype generator are optimized using source-label cross-entropy. A new candidate inventory is instantiated from linguistic metadata without fitting target-specific classifier weights. Target EEG is excluded from graph construction and training, while the source graph and learned parameters remain fixed during inference. Evaluation on four EEG speech datasets shows that UniSpeechEEG achieves the highest within-dataset accuracies among the compared methods. Separate leave-one-dataset-out (LODO) head comparisons reveal a performance gap relative to adapted classifiers, clarifying the challenge of transfer without target EEG.
\end{abstract}


\section{INTRODUCTION}
Intelligent interfaces encompass gesture recognition and brain--computer interfaces (BCIs)~\cite{lee2006gesture,jeong2022competition}. Speech BCIs aim to decode intended speech without audible articulation. Public electroencephalogram (EEG) datasets encompass inner speech commands, imagined phonemes, and directional words~\cite{nieto2022,feis2019,pressel2017}. Differences in recording configurations, languages, and label inventories limit transfer across datasets, motivating a shared output space for heterogeneous speech labels.

Deep metric learning and multiscale transformers have been explored for imagined speech and mental imagery decoding~\cite{lee2021decoding,ahn2023multiscale}. Conventional EEGNet and EEG-Conformer models learn temporal and spatial features for classification~\cite{eegnet2018,conformer2023}. Related speech research includes voice reconstruction from EEG and diffusion-based voice conversion~\cite{lee2023voicereconstruction,choi2023diffhiervc}. BIOT provides reusable representations across biosignal datasets~\cite{biot2023}. Beyond neural decoding, frequency-consistent audio generation and zero-shot speech synthesis have advanced acoustic modeling~\cite{kim2021fregan,lee2025hierspeechpp}. EEGPT further demonstrates the potential of pretrained EEG representations~\cite{eegpt2024}. However, reusable neural representations do not inherently provide classifiers for unseen speech label inventories.

Structured representations enable controllable speech synthesis through emotional style and intensity modeling~\cite{cho24_interspeech,cho2025emosphere++}. Dynamical graph convolutional neural networks (DGCNNs) have been explored for EEG emotion recognition, while brain network representations support mild cognitive impairment and autism spectrum disorder identification~\cite{dgcnn,yu2019weighted,zhao2020diagnosis}. Relational graph convolution enables message passing across distinct relation types~\cite{schlichtkrull2018}. Hierarchical speech synthesis and diffusion-based voice conversion have explored structured and disentangled speech representations~\cite{lee2022hierspeech,choi2024dddmvc}. These studies motivate structured linguistic representations for transferable speech classifiers.

We propose UniSpeechEEG, a barycentric speech intent prototype framework that constructs classifiers from a shared linguistic graph. Local speech labels are mapped to canonical nodes through metadata-defined correspondences encoding phonological, articulatory, semantic, and translation relations. Relational message passing produces shared node representations, from which dataset-specific classifier prototypes are generated through barycentric readout. A frozen EEG foundation encoder supports source-only training of the shared projection and prototype generator. New label inventories require only linguistic metadata, not additional classifier fitting.

\begin{figure*}[t]
\centering
\includegraphics[width=\textwidth,height=0.235\textheight,keepaspectratio]{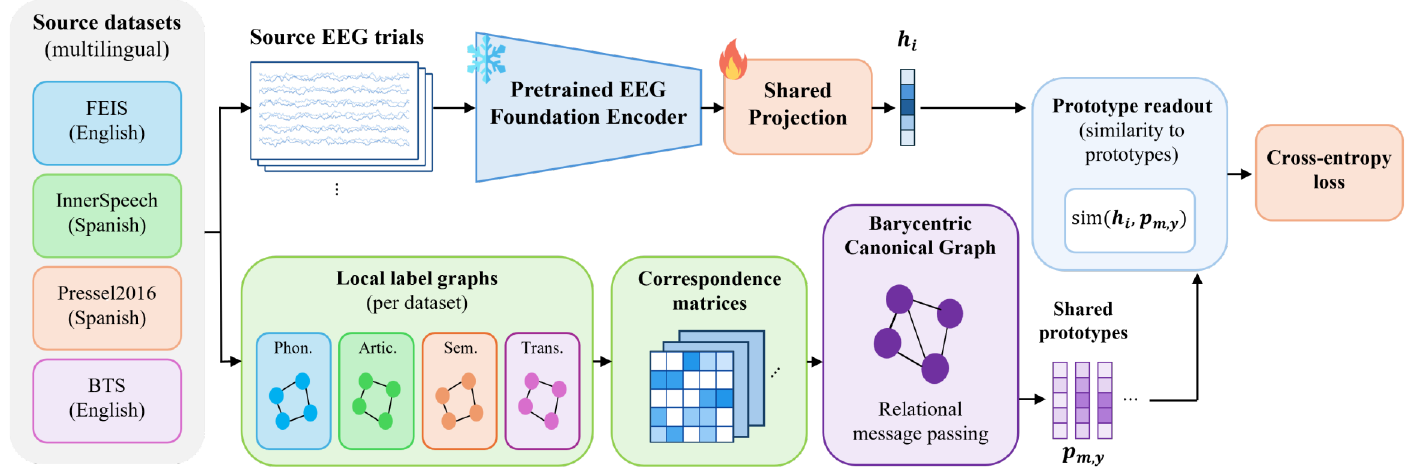}
\caption{Overview of the proposed framework. EEG signals are encoded using a frozen pretrained foundation model, while linguistic relations from multiple speech datasets are integrated into a shared barycentric canonical graph through metadata-defined correspondences. Relational message passing generates shared representations from which dataset-specific classifier prototypes are constructed. The shared projection and prototype generator are optimized using cross-entropy loss. At inference, target prototypes are generated from metadata without modifying the source graph or learned parameters.}
\label{fig:overview}
\end{figure*}

We evaluate the proposed framework through within-dataset classification and leave-one-dataset-out (LODO) transfer across four heterogeneous EEG speech datasets. The within-dataset results demonstrate consistent improvements over conventional EEG decoders and pretrained foundation models. Comparisons between prototype-based and fitted classification heads highlight the feasibility of metadata-based classifier generation while revealing the limitations of cross-dataset transfer without target EEG.

\section{METHODS}
\subsection{Problem Definition}
Fig.~\ref{fig:overview} illustrates UniSpeechEEG. Let $\mathcal{D}_m=\{(X_i^m,y_i^m)\}_{i=1}^{N_m}$ denote dataset $m$ with $N_m$ trials, $C_m$ channels, and $T_m$ time samples, with $X_i^m\in\mathbb{R}^{C_m\times T_m}$ and $y_i^m\in\mathcal{Y}_m$. Each label has linguistic attributes and a declared unit type, such as phoneme, syllable, word, or command. We use \emph{intent} to denote this task-defined speech target, not an assertion that all units share identical semantics.

Training uses datasets in $\sources$. For a held-out dataset $t\notin\sources$, inference selects from its candidate inventory $\mathcal{Y}_t$. Candidate names and linguistic metadata are available, but target EEG is not used to construct the graph, fit parameters, or select hyperparameters. This is closed-set target decoding without labeled target EEG, not unrestricted speech generation. Whether a target label expresses a new linguistic form of a known intent or a genuinely unsupported intent must be reported separately.

\subsection{Frozen EEG Foundation Encoder}
A pretrained encoder $f_{\theta_0}$ maps a trial and its channel and sampling metadata $c_i$ to a feature vector. A shared projection gives
\begin{equation}
 z_i=f_{\theta_0}(X_i,c_i),\qquad h_i=\normed{W_z z_i},
 \label{eq:encoder}
\end{equation}
where $\nu(v)=v/\|v\|_2$ for nonzero $v$. We freeze $\theta_0$ and optimize $W_z$ jointly with the prototype generator, where $W_z\in\mathbb{R}^{d\times d_z}$ and $d_z$ is the encoder output dimension. BIOT is used as the reference pretrained EEG encoder in the described configuration~\cite{biot2023}. The prototype mechanism is defined independently of the choice of pretrained backbone.

Preprocessing followed the checkpoint's channel and sampling interface, including anti-alias filtering before resampling. Fitted normalization used source training data only.

\subsection{Linguistic Graph Construction}
Each source inventory defines a label graph $G_m=(V_m,\{A_m^{(r)}\}_{r\in\relset},E_m)$. Here $V_m=\mathcal{Y}_m$, $E_m\in\mathbb{R}^{|V_m|\times d_e}$ contains common-space attributes, and $A_m^{(r)}$ contains nonnegative relations of type $r$. The relation types distinguish phonological similarity, shared articulatory properties, semantic relatedness, and translation equivalence. Inapplicable relations are excluded to avoid assigning semantic equivalence to phoneme pairs based solely on shared articulatory features.

Let $K$ canonical nodes describe speech units and intent attributes supported by the source inventories. A fixed correspondence matrix satisfies
\begin{equation}
 T_m\in\mathbb{R}_+^{|V_m|\times K},\qquad T_m\mathbf{1}_K=\mathbf{1}_{|V_m|}.
 \label{eq:transport}
\end{equation}
Its row $t_{m,y}=T_m[y,:]$ specifies how label $y$ distributes weight over canonical nodes. Correspondences are defined from linguistic metadata, not from EEG similarities, target outcomes, or independently learned class identifiers. Their construction rule must also apply to held-out labels. Attribute resources, relation rules, and correspondence matrices specify the model.

\subsection{Barycentric Canonical Graph}
Choose nonnegative dataset weights with $\sum_{m\in\sources}\omega_m=1$ and let $a_m=\omega_m/|V_m|$. Canonical occupancy and initial node features are
\begin{align}
 q&=\sum_{m\in\sources}a_mT_m^\top\mathbf{1}_{|V_m|},\qquad D_q=\diag(q),\label{eq:mass}\\
 H_B^{(0)}&=D_q^{-1}\sum_{m\in\sources}a_mT_m^\top E_m.\label{eq:barycenter}
\end{align}
Only nodes with $q_k>0$ are retained before computing $D_q^-1$. Each canonical feature is a normalized weighted average of contributing source-label attributes. With row-normalized local adjacencies, the shared relations are
\begin{equation}
 A_B^{(r)}=\sum_{m\in\sources}a_mT_m^\top A_m^{(r)}T_m.
 \label{eq:adjacency}
\end{equation}
Zero-degree rows remain zero. Here, \emph{barycentric} means weighted aggregation under metadata-defined correspondences rather than solving an optimal-transport or Wasserstein-barycenter problem. We apply relational message passing using row-normalized $\widehat A_B^{(r)}$~\cite{schlichtkrull2018}. The canonical representations are updated as
\begin{equation}
 H_B^{(\ell+1)}=\sigma\!\left(H_B^{(\ell)}W_0^{(\ell)}+\sum_{r\in\relset}\widehat A_B^{(r)}H_B^{(\ell)}W_r^{(\ell)}\right).
 \label{eq:rgcn}
\end{equation}
Here, $W_0^{(\ell)}$ and $W_r^{(\ell)}$ are trainable transformation matrices.
Self-transformations preserve node attributes, while relation-specific transformations exchange information among supported speech units. The source graph is fixed before target candidates are introduced.

\begin{table}[t]
\caption{Characteristics of four EEG speech datasets.}
\label{tab:datasets}
\centering
\scriptsize
\setlength{\tabcolsep}{3.5pt}
\renewcommand{\arraystretch}{1.15}
\begin{tabular}{@{}llcccrc@{}}
\toprule[1pt]
Dataset & Language & Classes & Sub. & Ch. & Hz & Trials \\
\midrule[0.5pt]
InnerSpeech\cite{nieto2022} & Spanish & 4 & 10 & 128 & 1,024 & 5,640 \\
FEIS\cite{feis2019} & English & 16 & 21 & 14 & 256 & 3,360 \\
Pressel2016\cite{pressel2017} & Spanish & 11 & 15 & 6 & 1,024 & 8,670 \\
BTS & English & 20 & 10 & 127 & 1,000 & 48,000 \\
\bottomrule[1pt]
\end{tabular}
\end{table}

\subsection{Prototype Learning and Inference}
After $L$ layers, let $B=H_B^{(L)}W_p\in\mathbb{R}^{K\times d}$, where $W_p$ projects graph features into the EEG embedding space. The candidate prototype and trial score are
\begin{equation}
 p_{m,y}=\normed{t_{m,y}B},\qquad s_{i,y}=\langle h_i,p_{m,y}\rangle/\tau,
 \label{eq:readout}
\end{equation}
where $\tau>0$ is shared. No dataset-specific class bias is used, because an independently fitted target bias would require additional target parameters. Standard cross-entropy trains the shared projection and graph parameters:
\begin{equation}
 \mathcal{L}=-\sum_{m\in\sources}\frac{\omega_m}{N_m}\sum_{i=1}^{N_m}\log\frac{\exp(s_{i,y_i^m})}{\sum_{y\in\mathcal{Y}_m}\exp(s_{i,y})}.
 \label{eq:loss}
\end{equation}
Dataset weights are fixed before testing. Linguistic knowledge enters through prototype parameterization, not an auxiliary EEG--text contrastive, domain-alignment, or distillation loss. 

At inference, $B$ and all learned parameters remain fixed. Target metadata supplies $T_t$, and $p_{t,y}$ is obtained from \eqref{eq:readout} without recomputing the source graph or fitting a target head. Targets with no valid correspondence or a zero readout require abstention and coverage reporting.

\section{EXPERIMENTAL RESULTS}
\subsection{Cross-Dataset Generalization}
Table~\ref{tab:datasets} summarizes the four EEG speech datasets. InnerSpeech contains four Spanish directional commands, the Fourteen-channel EEG with Imagined Speech (FEIS) dataset includes 16 English phonemes, Pressel2016 comprises five Spanish vowels and six directional commands, and the Brain-to-Speech (BTS) dataset contains 20 English words. BTS data collection was approved by the Institutional Review Board of the participating institution, and all participants provided written informed consent.

\begin{table}[t]
\caption{In-domain classification accuracy across four EEG datasets (mean $\pm$ standard deviation, \%). Top-5 accuracy is reported for FEIS, Pressel2016, and BTS. Bold and underlined values indicate the best and second-best results.}
\label{tab:accuracy}
\centering
\scriptsize
\setlength{\tabcolsep}{3.5pt}
\renewcommand{\arraystretch}{1.14}
\begin{tabular}{@{}lcccc@{}}
\toprule[1pt]
Method & InnerSpeech\cite{nieto2022} & FEIS\cite{feis2019} & Pressel2016\cite{pressel2017} & BTS \\
\midrule[0.5pt]
EEGNet\cite{eegnet2018} & 33.8$\pm$3.0 & 39.1$\pm$7.5 & 69.2$\pm$5.9 & 46.1$\pm$6.5 \\
ShallowConvNet\cite{rel-deepconvnet} & 32.4$\pm$3.3 & 38.6$\pm$7.3 & 68.8$\pm$6.1 & 45.6$\pm$6.3 \\
DeepConvNet\cite{rel-deepconvnet} & 34.1$\pm$3.6 & 40.8$\pm$7.7 & 70.6$\pm$6.0 & 47.9$\pm$6.7 \\
EEG-Conformer\cite{conformer2023} & 35.6$\pm$3.1 & 42.1$\pm$7.4 & 71.8$\pm$5.8 & 49.1$\pm$6.5 \\
DGCNN\cite{dgcnn}& 36.7$\pm$3.2 & \underline{43.5}$\pm$7.6 & 73.1$\pm$5.9 & \underline{50.3}$\pm$6.6 \\
\midrule[0.25pt]
BIOT\cite{biot2023} & 36.1$\pm$2.8 & 42.8$\pm$7.1 & 71.5$\pm$5.7 & 46.5$\pm$6.2 \\
EEGPT\cite{eegpt2024} & \underline{37.4}$\pm$3.0 & 40.2$\pm$7.0 & \underline{73.4}$\pm$5.6 & 47.2$\pm$6.3 \\
\midrule[0.25pt]
\rowcolor{tabgray}
\textbf{Ours} & \textbf{38.2}$\pm$2.9 & \textbf{43.9}$\pm$7.3 & \textbf{75.4}$\pm$5.6 & \textbf{50.7}$\pm$6.4 \\
\bottomrule[1pt]
\end{tabular}
\end{table}

\begin{table}[t]
\caption{Measured Top-5 classification accuracy (\%) for prototype-based and fitted classification heads in within-dataset and LODO evaluation.}
\label{tab:transfer}
\centering
\scriptsize
\setlength{\tabcolsep}{2.5pt}
\renewcommand{\arraystretch}{1.14}
\begin{minipage}{0.49\columnwidth}
\centering
\begin{tabular}{@{}lcc@{}}
\toprule[1pt]
Dataset & Proto. & Linear \\
\midrule[0.5pt]
FEIS\cite{feis2019} & 42.5 & 48.6 \\
Pressel2016\cite{pressel2017} & 63.8 & 70.4 \\
BTS & 41.2 & 47.9 \\
\bottomrule[1pt]
\end{tabular}
\vspace{2pt}

\textbf{(a) Within-dataset}
\end{minipage}\hfill
\begin{minipage}{0.49\columnwidth}
\centering
\begin{tabular}{@{}lcc@{}}
\toprule[1pt]
Dataset & Proto. & Adapted \\
\midrule[0.5pt]
FEIS\cite{feis2019} & 34.7 & 39.8 \\
Pressel2016\cite{pressel2017} & 50.2 & 57.3 \\
BTS & 33.6 & 38.1 \\
\bottomrule[1pt]
\end{tabular}
\vspace{2pt}

\textbf{(b) LODO}
\end{minipage}
\end{table}

LODO evaluation used three datasets for graph construction and training and held out the fourth for testing. The model was trained for 200 epochs using AdamW with a learning rate of $10^{-3}$, weight decay of $10^{-4}$, and batch size of 32. The graph used $K=24$ canonical nodes, an attribute dimension of $d_e=32$, and a temperature of $\tau=0.07$. Hyperparameters were selected using source-only validation, with target EEG reserved for evaluation. All experiments used a fixed random seed of 42.

% BTS data collection was approved by the Korea University Institutional Review Board (KUIRB-2025-0547-01), and all participants provided written informed consent.

\subsection{Baseline Comparisons}
Table~\ref{tab:accuracy} compares complete decoding methods, including conventional EEG decoders and pretrained foundation models: EEGNet, ShallowConvNet, DeepConvNet, EEG-Conformer, DGCNN, BIOT, and EEGPT. Table~\ref{tab:transfer} instead compares prototype-based heads with independently fitted linear heads within datasets and adapted heads in LODO evaluation. These comparisons distinguish overall decoding performance from differences among classification heads.

\subsection{Evaluation Metrics}
Table~\ref{tab:accuracy} reports the mean and standard deviation of top-1 accuracy for the four-class InnerSpeech dataset and top-5 accuracy for FEIS, Pressel2016, and BTS. Table~\ref{tab:transfer} reports top-5 classification accuracy for the latter three datasets under both evaluation settings. Because the tables address different evaluation objectives, the results should be interpreted separately rather than treated as directly interchangeable. The reported head comparisons alone do not isolate the specific effect of relational message passing.

\subsection{Results and Analysis}
In Table~\ref{tab:accuracy}, our model achieved 38.2\% on InnerSpeech, 43.9\% on FEIS, 75.4\% on Pressel2016, and 50.7\% on BTS. These scores exceeded the strongest reported baseline in each dataset by 0.8, 0.4, 2.0, and 0.4 percentage points, respectively. Among the baselines, EEGPT performed best on InnerSpeech and Pressel2016, whereas DGCNN led on FEIS and BTS. The in-domain advantage is consistent across datasets, although margins remain modest.

Table~\ref{tab:transfer} compares heads on FEIS, Pressel2016, and BTS. Within datasets, prototype accuracies were 42.5\%, 63.8\%, and 41.2\%, versus 48.6\%, 70.4\%, and 47.9\% for linear heads. In LODO, the source-trained projection $W_p$ generated target classifiers from metadata alone, obtaining 34.7\%, 50.2\%, and 33.6\%, versus 39.8\%, 57.3\%, and 38.1\% for adapted heads. Metadata-conditioned transfer is feasible but does not outperform adapted heads.

\section{DISCUSSION}
The proposed generalization mechanism resides in the output parameterization. Our model constrains candidate prototypes to share canonical support without requiring identical label inventories. However, labels outside this support or those with indistinguishable prototype representations cannot be resolved through graph relations alone. Linguistic prototypes also cannot compensate for EEG representations that lack discriminative neural information.

Freezing the foundation encoder decouples representation learning from prototype construction while reducing trainable components. Despite improved within-dataset accuracy, prototype generation does not guarantee superior transfer performance over fitted classifiers, motivating a graph-free ablation to isolate relational message passing. Linguistic equivalence does not necessarily imply neural equivalence, as translation relations encode semantic correspondence rather than identical neural responses across languages.

\section{CONCLUSION}
This paper presented a unified barycentric speech intent prototype learning framework that generates dataset-specific classifiers from multilingual label metadata through a shared linguistic graph. Our model achieved the highest within-dataset accuracies among the compared baselines across four EEG speech datasets, but LODO head comparisons revealed lower performance than adapted classifiers, indicating that prototype generation alone does not guarantee superior transfer. These findings highlight the utility of shared prototype parameterization while clarifying the remaining challenges of generalizing to previously unseen heterogeneous speech inventories without access to target EEG.

\bibliographystyle{jabbrv_IEEEtran}
\bibliography{references}
\end{document}